\PassOptionsToPackage{table}{xcolor}
\documentclass[letterpaper]{article}
\usepackage[preprint]{aaai2027}
\usepackage[hyphens]{url}
\usepackage{graphicx}
\usepackage{natbib}
\usepackage{caption}
\usepackage{amsmath,amssymb}
\usepackage{booktabs}
\usepackage{multirow}
\usepackage{xcolor}
\usepackage{colortbl}
\usepackage{threeparttable}
\usepackage{placeins}
\usepackage[final]{microtype}
\usepackage[ruled,lined,linesnumbered]{algorithm2e}
\DontPrintSemicolon
\SetKwInput{KwIn}{Input}
\SetKwInput{KwOut}{Output}
\SetKwComment{Comment}{// }{}
\SetCommentSty{normalfont}

\usepackage{tabularx}
\usepackage{array}

\newcolumntype{Y}{>{\centering\arraybackslash}X}

\title{Transferable Adversarial Attacks via Evidence-Augmented Gradient Construction}
\author{
    Yaohua Liu\textsuperscript{\rm 1},
    Yifan Guo\textsuperscript{\rm 2},
    Jiaxin Gao\textsuperscript{\rm 3}\corresponding,
    Zhu Liu\textsuperscript{\rm 2},
    Risheng Liu\textsuperscript{\rm 2}
}
\affiliations{
    \textsuperscript{\rm 1}School of Computing \& Data Science, The University of Hong Kong\\
    \textsuperscript{\rm 2}School of Software Technology, Dalian University of Technology\\
    \textsuperscript{\rm 3}Department of Data Science and Artificial Intelligence, The Hong Kong Polytechnic University\\
    \{liuyaohua.918, friscoguo\}@gmail.com, jiaxinn.gao@outlook.com, liuzhucv@gmail.com, rsliu@dlut.edu.cn
}

\newcommand{\sg}{\operatorname{sg}}
\newcommand{\proj}{\operatorname{Proj}}

\newcommand{\eqs}[1]{\mbox{\small$\displaystyle #1$}}

\begin{document}
\maketitle
\setlength{\emergencystretch}{1em}
\setlength{\parfillskip}{0pt plus .55\columnwidth}
\clubpenalty=10000
\widowpenalty=10000
\displaywidowpenalty=10000

\begin{abstract}
Existing transferable adversarial attacks mainly refine optimization trajectories, input transformations, or surrogate models, yet rarely examine how each single-step attack gradient itself is constructed. However, the instantaneous cross entropy gradient conflates multiple competing class boundaries and can inherit representation biases specific to the surrogate, causing optimization to favor directions that are locally effective yet poorly transferable across unseen models. We propose \textit{\textbf{Evidence-Augmented Gradient Construction (EAGC)}}, a training-free and plug-compatible framework that reconstructs each attack update using complementary classifier boundary and self-supervised semantic evidence. At each iteration, EAGC first extracts a locally supported consensus direction from a family of competitive rival boundaries together with complementary classifier probes, and then probes the semantic motion induced by this direction through a frozen self-supervised observer to obtain direction-conditioned semantic evidence. Both auxiliary sources are integrated with the original attack objective through conflict-restricted composition while preserving the optimization pipeline. Extensive evaluations across diverse attack families, heterogeneous victim architectures, defense mechanisms, and surrogate backbones demonstrate that EAGC consistently strengthens existing transferable attacks without altering their original optimization procedures. Code is available at \url{https://github.com/callous-youth/EAGC}.
\end{abstract}

\section{Introduction}
Adversarial examples reveal a persistent gap between predictive accuracy and local robustness, motivating extensive defenses via adversarial training and input preprocessing~\cite{jiao2023pearl,liu2026past}. This vulnerability remains acute in black-box deployments, where the victim architecture, parameters, training procedure, and defense pipeline are inaccessible~\cite{papernot2016transferability}. Transfer attacks address this setting by crafting adversarial perturbations on a white-box surrogate and applying them directly to unseen victims~\cite{dong2018momentum}. Because they require no victim queries, transfer attacks provide both a practical threat model and a scalable benchmark for evaluating robustness across heterogeneous models~\cite{gu2024survey}.

Prior work improves adversarial transferability by modifying different parts of the surrogate optimization pipeline. Momentum and variance-aware updates stabilize the optimization trajectory, input transformations diversify the surrogate view, intermediate feature objectives target representations shared across architectures, and model-level strategies adjust backpropagation or aggregate multiple surrogate hypotheses~\cite{xie2019diversity,dong2019translation,li2020learning,li2023mba,li2025enhancing,liu2025vitredundancy}. Recent methods further expand this support by modeling perturbation distributions (MultiANDA~\cite{fang2024multianda}), promoting ensemble diversity~\cite{tang2024ensemble}, harvesting training checkpoints~\cite{li2025checkpoints}, randomizing operators in hypothesis space (OPS~\cite{guo2025ops}), or coupling perturbation initialization and optimization through bilevel formulations~\cite{liu2024advancing,liu2026anchoring,liu2026learning}. Despite their diversity, these approaches focus on where gradients are evaluated, how trajectories are stabilized, or which surrogate variations supply them, rather than reconstructing the instantaneous cross entropy gradient at each step.

This omission introduces limitations at both the classifier and representation levels. At the classifier level, the cross entropy gradient suppresses the true class while promoting a mixture of incorrect classes whose decision boundaries may diverge or conflict. Following only the top rival risks overfitting a transient surrogate boundary, whereas averaging all classes dilutes locally active competitors. At the representation level, an update that succeeds on a supervised surrogate may exploit architecture-specific cues that fail to transfer across model families. Self-supervised representations provide a label-free semantic feature space, yet maximizing a fixed global feature discrepancy need not align with the local attack direction at the current iterate. A transferable update should therefore combine locally supported rival boundary evidence with semantic evidence conditioned on the current direction, while preventing auxiliary signals from opposing the primary attack objective.

We propose \emph{Evidence-Augmented Gradient Construction (EAGC)}, an online gradient construction framework that integrates directly into existing iterative attacks without attack training or victim feedback. EAGC reconstructs each step in three coordinated operations. First, \emph{Rival Consensus Gradient Augmentation (RCGA)} identifies the highest-scoring incorrect classes as a local rival family, aggregates boundary directions supported by their centroid, and pairs them with complementary classifier probes. Second, \emph{Direction-Conditioned Semantic Transport (DCST)} probes a short projected step along the RCGA direction through a frozen DINOv2 observer~\cite{oquab2024dinov2}, measures the induced patch token displacement, and maps local agreement with that detached motion back to the input. Third, \emph{Conflict-Restricted Evidence Composition (CREC)} anchors auxiliary directions to the cross entropy gradient and projects out conflicting components before passing the final gradient to the unchanged base attack. Unlike generative attacks trained with self-supervised features~\cite{wu2025dsva}, EAGC operates online per image while keeping the surrogate, observer, and base optimization rules intact.

Our contributions are threefold:
\begin{itemize}
    \item \textbf{Gradient evidence perspective.} We frame transferability through the lens of single-step gradient construction, showing that rival boundary consensus and direction-conditioned semantic motion provide complementary transfer signals beyond the standard cross entropy gradient.

    \item \textbf{Modular EAGC framework.} We design EAGC by combining RCGA, DCST, and CREC into a training-free, plug-compatible module that constructs conflict-filtered updates while preserving the projection, momentum, and transformation rules of existing attacks.

    \item \textbf{Comprehensive and controlled evaluation.} Across 16 matched attack configurations, 13 heterogeneous victims, five defenses, and both CNN and Transformer surrogates, EAGC consistently improves transferability, with controlled ablations confirming its gains over same-observer fixed-reference baselines.
\end{itemize}

\section{Related Work}
\paragraph{Optimization and Input Transformation.}
Iterative transfer attacks improve generalization without victim queries: MI-FGSM~\cite{dong2018momentum} stabilizes updates via momentum, DI-FGSM~\cite{xie2019diversity} and TI-FGSM~\cite{dong2019translation} diversify spatial views, and FoolMix combines dual blending with momentum direction updates~\cite{li2024foolmix}. Recent distributional methods further model asymptotic perturbation mixtures (MultiANDA~\cite{fang2024multianda}) or randomize operators in hypothesis space (OPS~\cite{guo2025ops}). Building on hierarchical and bilevel optimization advances for complex vision and adversarial learning~\cite{liu2023averaged,gao2024collaborative,gao2024enhancing,liu2025augmenting}, bilevel transfer frameworks couple perturbation initialization with dynamic sequence truncation~\cite{liu2024advancing} or manifold-anchored and minimax optimization~\cite{liu2026anchoring,liu2026learning}. Whereas these approaches redesign outer-inner optimization dynamics, evaluation distributions, or temporal aggregation, EAGC remains single-level and training-free, directly reconstructing the evidence carried by each instantaneous gradient step.

\paragraph{Surrogate and Ensemble Strategies.}
Model-level methods reduce reliance on a single parameter state or computational graph. SGM attenuates residual gradients during backpropagation~\cite{wu2020sgm}, Bayesian substitutes approximate weight uncertainty~\cite{li2023mba}, and ensemble diversity methods optimize vulnerabilities shared across multiple surrogates~\cite{tang2024ensemble}. Checkpoint ensembles harvest parameter diversity from one training trajectory~\cite{li2025checkpoints}, and spatial adversarial alignment adapts a surrogate toward a witness model to improve cross-architecture transfer~\cite{chen2026boosting}. In contrast, EAGC requires neither surrogate fine-tuning nor multiple supervised models, extracting multi-boundary consensus from one surrogate via RCGA while querying one frozen self-supervised observer via DCST.

\paragraph{Representation-Based Transfer Objectives.}
Feature and attention attacks exploit representations that transfer better across architectures than final logits, including intermediate activations~\cite{inkawhich2019feature}, attention-guided corruption~\cite{wu2020boosting}, multi-feature attention aggregation (MFAA)~\cite{10833658}, and trained alignment networks~\cite{li2025enhancing}. For Vision Transformers, recent methods regularize token gradients or exploit computational redundancy to prevent source-specific attention pathways~\cite{zhang2023tgr,liu2025vitredundancy}. Self-supervised foundation models supply another transferable space: DINOv2 learns label-free patch descriptors~\cite{oquab2024dinov2}, and DSVA combines DINO and MAE features inside a trained adversarial generator~\cite{wu2025dsva}. DCST differs in both objective and regime because, rather than training a generator or alignment network or maximizing a fixed feature discrepancy, it probes local patch token displacement along the current RCGA direction and differentiates agreement online.

\paragraph{Targeted and Cross-Architecture Transfer.}
Targeted transfer poses a stricter challenge because heterogeneous models must reach a prescribed target class rather than merely leave the true region, and prior work addresses this by flattening surrogate loss landscapes through model self-enhancement~\cite{wu2024selfenhance}. Evaluating across CNNs, adversarially trained ensembles, and Transformers therefore tests whether a method removes surrogate-specific bias rather than exploiting CNN similarity. Together, prior methods control where gradients are evaluated, how trajectories are stabilized, or which representations supply objectives, whereas EAGC composes rival consensus and conditioned semantic motion asymmetrically around the cross entropy anchor, contrasting with symmetric multi-task gradient surgery such as PCGrad~\cite{yu2020gradient}.

\section{Methodology}
\subsection{Problem Formulation and Perspective}
Let $\boldsymbol{x}\in[0,1]^d$ denote an image with label $y$, $f_s$ an accessible surrogate, and $\boldsymbol{z}_s(\boldsymbol{x})\in\mathbb{R}^{C}$ its logit vector. We seek an adversarial example $\boldsymbol{x}^{\mathrm{adv}}$ in the feasible set $\mathcal{B}_{\epsilon}(\boldsymbol{x})=\{\boldsymbol{u}:\|\boldsymbol{u}-\boldsymbol{x}\|_\infty\leq\epsilon,\,\boldsymbol{u}\in[0,1]^d\}$. Under the black-box transfer setting, perturbations are crafted solely on $f_s$ without access to victim parameters, gradients, or queries. A conventional iterative attack computes the surrogate cross entropy (CE) gradient and performs a projected update:
\begin{equation}
\eqs{\begin{aligned}
\boldsymbol{g}_t^{\mathrm{ce}}&=\nabla_{\boldsymbol{x}_t}\mathcal{L}_{\mathrm{ce}}(f_s(\boldsymbol{x}_t),y),\\
\boldsymbol{x}_{t+1}&=\proj_{\mathcal{B}_{\epsilon}(\boldsymbol{x})}\!\left(\boldsymbol{x}_t+\alpha\,\operatorname{sign}(\boldsymbol{g}^{\mathrm{ce}}_t)\right).
\end{aligned}}
\label{eq:base_update}
\end{equation}
The key observation is that $\boldsymbol{g}_t^{\mathrm{ce}}$ is an aggregate signal that mixes conflicting rival boundaries. Using only the top rival risks overfitting a transient surrogate boundary, whereas averaging all classes dilutes active competitors; meanwhile, unconditioned self-supervised objectives lack label awareness. EAGC therefore reconstructs the update in two stages: RCGA extracts consensus boundary and classifier evidence around $\boldsymbol{g}_t^{\mathrm{ce}}$ (with CREC filtering conflicts), and DCST probes local patch motion along that direction through a frozen observer before fusing compatible signals for the base attack.

\subsection{Rival Consensus Gradient Augmentation}
\paragraph{Rival Boundary Evidence Decomposition.}
At iteration $t$, let $\mathcal{R}_t=\operatorname{arg\,TopK}_{c\ne y}\,z_{s,c}(\boldsymbol{x}_t)$ contain the $K$ largest logit incorrect classes. For each $r\in\mathcal{R}_t$, we compute the local true to rival margin gradient
\begin{equation}
\eqs{\boldsymbol{b}_{t,r}=\nabla_{\boldsymbol{x}_t}\big[z_{s,r}(\boldsymbol{x}_t)-z_{s,y}(\boldsymbol{x}_t)\big].}
\label{eq:rival_boundary}
\end{equation}
This decomposition separates local class competitiveness from update construction. Logit rank determines which rivals are relevant, whereas directional agreement determines how strongly their boundaries contribute to the transferable update.

\paragraph{Scale-Aligned Rival Consensus.}
Margin, logit, and representation gradients can have substantially
different numerical scales. Direct aggregation would therefore make
their contributions depend on raw magnitude rather than directional
evidence. We define a rescaling operator anchored to the CE gradient:
\begin{equation}
\eqs{\mathcal{N}_t(\boldsymbol{v})
=
\boldsymbol{v}\,
\frac{
\max\!\left(d^{-1}\lVert \boldsymbol{g}_t^{\mathrm{ce}}\rVert_1,\xi_{\mathrm n}\right)
}{
\max\!\left(d^{-1}\lVert\boldsymbol{v}\rVert_1,\xi_{\mathrm n}\right)
},}
\label{eq:normalization}
\end{equation}
where $d=C_{\mathrm{in}}HW$ is the number of input coordinates and
$\xi_{\mathrm n}>0$ ensures numerical stability. The operator is
applied independently to each image.

Let $\widetilde{\boldsymbol{b}}_{t,r}=\mathcal{N}_t(\boldsymbol{b}_{t,r})$ denote a scale aligned
boundary gradient. We construct the corresponding centroid as
$\overline{\boldsymbol{b}}_t=\mathcal{N}_t\big(
|\mathcal R_t|^{-1}\sum_{r\in\mathcal R_t}\widetilde{\boldsymbol{b}}_{t,r}
\big)$. Denote its positive cosine agreement with each rival boundary by
$a_{t,r}=[\cos(\widetilde{\boldsymbol{b}}_{t,r},\overline{\boldsymbol{b}}_t)]_+$. The normalized rival
weights and the resulting consensus direction are
\begin{equation}
\eqs{\begin{aligned}
w_{t,r}&=\frac{a_{t,r}}{\max\{\sum_{j\in\mathcal R_t}a_{t,j},\,\xi_{\mathrm w}\}},\\
\boldsymbol{b}_t^{\mathrm{con}}&=\mathcal N_t\!\bigl(\textstyle\sum_{r\in\mathcal R_t}w_{t,r}\widetilde{\boldsymbol{b}}_{t,r}\bigr).
\end{aligned}}
\label{eq:consensus}
\end{equation}
Here, $\xi_{\mathrm w}>0$ ensures stable weight normalization. Rivals aligned with the centroid $\overline{\boldsymbol{b}}_t$ receive larger weights while orthogonal or opposing outliers are zeroed out by $[\cdot]_+$; this consensus filter suppresses incidental class-specific noise while retaining boundary directions shared across locally competitive rivals on the surrogate.

\paragraph{Complementary Classifier Evidence Probing.}
Boundary consensus captures relative margins but omits direct confidence decay and feature separation. RCGA adds two logit probes ($\boldsymbol{q}_{t,1:2}$) to suppress the true class and lift rival logits. When pooled features $\boldsymbol{h}_s(\boldsymbol{x}_t)$ and head weights $\boldsymbol{w}_{s,c}$ are accessible ($M=4$), cosine alignments $e_{t,c}=\langle\widehat{\boldsymbol{h}}_s(\boldsymbol{x}_t),\widehat{\boldsymbol{w}}_{s,c}\rangle$ ($\widehat{\cdot}$ denotes $\ell_2$ normalization) add a contrast steering $\widehat{\boldsymbol{h}}_s$ toward rival weights and a negative residual variance minimizing dispersion so support spreads across competitors rather than collapsing onto one rival. Rescaling each probe via $\mathcal{N}_t$ prevents raw logit magnitudes from dominating cosine-feature gradients when forming $\boldsymbol{p}_t$:
\begin{equation}
\eqs{\begin{aligned}
\boldsymbol{q}_{t,1:2}&=\nabla_{\boldsymbol{x}_t}\!\big[-z_{s,y}(\boldsymbol{x}_t),\;K^{-1}\!\textstyle\sum_{r\in\mathcal R_t}z_{s,r}(\boldsymbol{x}_t)\big],\\
\boldsymbol{q}_{t,3:4}&=\nabla_{\boldsymbol{x}_t}\!\big[-e_{t,y}+K^{-1}\!\textstyle\sum_{r\in\mathcal R_t}e_{t,r},\;-\operatorname{Var}(\widetilde{\boldsymbol e}_t)\big],\\
\boldsymbol{p}_t&=\mathcal N_t\!\left(M^{-1}\!\textstyle\sum_{m=1}^{M}\mathcal N_t(\boldsymbol{q}_{t,m})\right),
\end{aligned}}
\label{eq:probes}
\end{equation}
where $\widetilde{\boldsymbol e}_t$ sets $\widetilde e_{t,y}=0$ and $\widetilde e_{t,c}=e_{t,c}$ for $c\neq y$. Surrogates without pooled head access retain only the two logit probes ($M=2$).

\paragraph{Conflict-Restricted Evidence Composition.}
The boundary consensus and classifier evidence are designed to complement, rather than replace, the CE objective. Given an auxiliary direction $\boldsymbol{a}$ and a reference direction $\boldsymbol{r}$, we remove the projection of $\boldsymbol{a}$ onto $\boldsymbol{r}$ only when they conflict and compose two sources around $\boldsymbol{g}_t^{\mathrm{ce}}$:
\begin{equation}
\eqs{\begin{aligned}
\mathcal P(\boldsymbol{a}\mid\boldsymbol{r})
&=\boldsymbol{a}-\mathbb I[\langle\boldsymbol{a},\boldsymbol{r}\rangle<0]\frac{\langle\boldsymbol{a},\boldsymbol{r}\rangle}{\max\{\|\boldsymbol{r}\|_2^2,\xi_{\mathrm n}\}}\boldsymbol{r},\\
\widehat{\boldsymbol u}&=\mathcal P(\mathcal N_t(\boldsymbol{u})\mid\boldsymbol{g}_t^{\mathrm{ce}}),\qquad
\widehat{\boldsymbol v}=\mathcal P(\mathcal N_t(\boldsymbol{v})\mid\boldsymbol{g}_t^{\mathrm{ce}}),\\
\boldsymbol u'&=\mathcal P(\widehat{\boldsymbol u}\mid\widehat{\boldsymbol v}),\qquad\quad\;
\boldsymbol v'=\mathcal P(\widehat{\boldsymbol v}\mid\boldsymbol u').
\end{aligned}}
\label{eq:surgery}
\end{equation}
Applying Eq.~\eqref{eq:surgery} to $(\boldsymbol{u},\boldsymbol{v})=(\boldsymbol{b}_t^{\mathrm{con}},\boldsymbol{p}_t)$ leaves orthogonal or positively aligned components untouched while first filtering each scale-aligned auxiliary against $\boldsymbol{g}_t^{\mathrm{ce}}$ and then reducing conflict between the two auxiliaries sequentially. This hierarchy suppresses negative overlap with CE ascent before resolving mutual interference between the boundary and probe branches. Their aggregate defines $\boldsymbol{a}_t^{\mathrm{RCGA}}=\mathcal N_t(\boldsymbol u'+\boldsymbol v')$, and the resulting RCGA gradient is $\boldsymbol{g}_t^{\mathrm{RCGA}}=\boldsymbol{g}_t^{\mathrm{ce}}+\boldsymbol{a}_t^{\mathrm{RCGA}}$. Unlike PCGrad~\cite{yu2020gradient}, which treats competing task gradients symmetrically, CREC anchors the composition of transfer evidence to the CE gradient.

\subsection{Direction-Conditioned Semantic Transport}

\paragraph{RCGA-Conditioned Semantic Probe.}
While RCGA purifies classifier evidence, signals drawn solely from $f_s$ can inherit surrogate-specific features; DCST instead measures how this conditioned direction perturbs a representation learned independently of $f_s$ via a frozen public DINOv2 ViT-S/14 observer $\Phi$ with input gradients retained. Probing along $\boldsymbol{g}_t^{\mathrm{RCGA}}$ keeps the self-supervised query aligned with attack intent rather than drifting along irrelevant textures, yielding the projected look-ahead point
\begin{equation}
\eqs{\boldsymbol{x}_t^+
=
\proj_{\mathcal B_{\epsilon}(\boldsymbol{x})}
\left(
\boldsymbol{x}_t+\alpha_s\operatorname{sign}(\boldsymbol{g}_t^{\mathrm{RCGA}})
\right),}
\label{eq:lookahead}
\end{equation}
where $\alpha_s$ denotes the semantic probe step and defaults to the
attack step size $\alpha$. The look-ahead point is not used as the next
attack iterate. Instead, it is a temporary observation point for
measuring the change in the observer's normalized patch token
representation induced by the RCGA direction.

\begin{algorithm}[t]
	\caption{Evidence-Augmented Gradient Construction (EAGC)}
	\label{alg:eagc}
	\KwIn{Image $(\boldsymbol{x},y)$; surrogate $f_s$; frozen observer $\Phi$; base update $\mathcal{U}_{\mathcal A}$; $\ell_\infty$ radius $\epsilon$; step size $\alpha$; probe step $\alpha_s$; iterations $T$; rival count $K$.}
	\KwOut{Adversarial example $\boldsymbol{x}^{\mathrm{adv}}$.}
	Initialize $\boldsymbol{\delta}_0\gets\boldsymbol{0}$ and attack state $H_0^{\mathcal A}$\;
	\For{$t=0$ \KwTo $T-1$}{
		$\boldsymbol{x}_t\gets\boldsymbol{x}+\boldsymbol{\delta}_t$\;
		$\mathcal R_t\gets\operatorname{TopK}_{c\in\mathcal{Y}\setminus\{y\}}z_{s,c}(\boldsymbol{x}_t)$ \Comment*[r]{top-$K$ rivals}
		\Comment{\textbf{\textit{Stage 1: RCGA boundary \& logits (Eqs. 2--6)}}}
		$(\boldsymbol{g}_t^{\mathrm{ce}},\boldsymbol{a}_t^{\mathrm{RCGA}})\gets\operatorname{RCGA}(f_s,\boldsymbol{x}_t,y,\mathcal R_t)$\;
		$\boldsymbol{g}_t^{\mathrm{RCGA}}\gets\boldsymbol{g}_t^{\mathrm{ce}}+\boldsymbol{a}_t^{\mathrm{RCGA}}$\;
		\Comment{\textbf{\textit{Stage 2: DCST probe \& fusion (Eqs. 6--9)}}}
		$\boldsymbol{x}_t^+\gets\proj_{\mathcal B_\epsilon(\boldsymbol{x})}\bigl(\boldsymbol{x}_t+\alpha_s\operatorname{sign}(\boldsymbol{g}_t^{\mathrm{RCGA}})\bigr)$\;
		$\boldsymbol{g}_t^{\mathrm{DCST}}\gets\operatorname{DCST}(\Phi,\boldsymbol{x}_t,\boldsymbol{x}_t^+)$ \Comment*[r]{token motion}
		$\boldsymbol{g}_t^{\mathrm{EAGC}}\gets\operatorname{CREC}(\boldsymbol{g}_t^{\mathrm{ce}},\boldsymbol{a}_t^{\mathrm{RCGA}},\boldsymbol{g}_t^{\mathrm{DCST}})$\;
		$(\boldsymbol{\delta}_{t+1},H_{t+1}^{\mathcal A})\gets\mathcal{U}_{\mathcal A}(\boldsymbol{g}_t^{\mathrm{EAGC}};\boldsymbol{\delta}_t,H_t^{\mathcal A},\epsilon,\alpha)$\;
	}
	\Return{$\boldsymbol{x}^{\mathrm{adv}}\gets\boldsymbol{x}+\boldsymbol{\delta}_T$}\;
\end{algorithm}

\paragraph{Detached Patch-Token Transport.}
Let $\Phi_p(\cdot)$ denote the normalized representation of patch $p$. We define the detached unit displacement
\begin{equation}
\eqs{\boldsymbol{d}_{t,p}=\sg\!\left[\frac{\Phi_p(\boldsymbol{x}_t^+)-\Phi_p(\boldsymbol{x}_t)}{\|\Phi_p(\boldsymbol{x}_t^+)-\Phi_p(\boldsymbol{x}_t)\|_2+\xi_{\mathrm d}}\right],}
\label{eq:token_velocity}
\end{equation}
where $\sg[\cdot]$ denotes the stop-gradient operator and $\xi_{\mathrm d}>0$ ensures numerical stability. Rather than maximizing a global feature distance, DCST encourages the current image to follow this locally induced semantic displacement via the transport objective and input gradient
\begin{equation}
\eqs{\begin{aligned}
\mathcal{L}_{\mathrm{trans}}(\boldsymbol{x}_t)&=\frac{1}{P}\textstyle\sum_{p=1}^{P}\langle \Phi_p(\boldsymbol{x}_t),\boldsymbol{d}_{t,p}\rangle,\\
\boldsymbol{g}_t^{\mathrm{DCST}}&=\nabla_{\boldsymbol{x}_t}\mathcal{L}_{\mathrm{trans}}(\boldsymbol{x}_t).
\end{aligned}}
\label{eq:transport}
\end{equation}
Here $\sg[\cdot]$ fixes the observed displacement only during the current backward pass: $\boldsymbol{d}_{t,p}$ is recomputed at every iteration $t$ but treated as a constant target when differentiating $\mathcal L_{\mathrm{trans}}$. Consequently, $\partial\mathcal L_{\mathrm{trans}}/\partial \Phi_p=P^{-1}\boldsymbol{d}_{t,p}$, mapping this prescribed patch token direction back to input space without differentiating through the target construction or look-ahead point. Normalizing each patch displacement in Eq.~\eqref{eq:token_velocity} further limits the influence of its raw magnitude on the transport target.

\paragraph{Evidence-Augmented Gradient Fusion.}
Reapplying Eq.~\eqref{eq:surgery} to $(\boldsymbol{u},\boldsymbol{v})=(\boldsymbol{g}_t^{\mathrm{DCST}},\boldsymbol{a}_t^{\mathrm{RCGA}})$ reconciles the semantic transport response and calibrated classifier auxiliary around the CE anchor without extra masks or inner optimization loops. Summing the surviving components with $\boldsymbol{g}_t^{\mathrm{ce}}$ and rescaling forms $\boldsymbol{g}_t^{\mathrm{EAGC}}=\mathcal N_t(\boldsymbol{g}_t^{\mathrm{ce}}+\boldsymbol u'+\boldsymbol v')$, preserving the base attack's projection, momentum update, and input transformation rules while keeping $\Phi$ frozen.

Algorithm~\ref{alg:eagc} illustrates a zero start; in practice, initialization of $\boldsymbol{\delta}_0$ and internal optimizer state $H_t^{\mathcal A}$ follows the base attack. Each iteration extracts a conflict-filtered classifier proposal from the surrogate (Stage~1), probes local patch motion along that direction through the frozen observer, and merges both compatible signals into the gradient supplied to $\mathcal{U}_{\mathcal A}$ (Stage~2).

\section{Experiments}

\subsection{Experimental Setup}
\paragraph{Dataset, Metric, and Transfer Protocol.}
Following BPA~\cite{wang2023bpa}, we evaluate on 5,000 ImageNet validation images~\cite{russakovsky2015imagenet} correctly classified by the surrogate. Adversarial examples are generated on a white-box surrogate and transferred without victim queries, gradients, or confidence scores. Unless otherwise specified, ResNet-50~\cite{he2016resnet} serves as the source model. We report attack success rate (ASR), defined as the percentage of adversarial examples inducing victim misclassification over the selected images, and aggregate results within and across architecture families. Each baseline/Ours pair shares the image set, surrogate, base attack, companion strategy, and victims, with the enhanced variant additionally applying EAGC and its frozen observer.

\paragraph{Victim Architectures and Defense Mechanisms.}
The 13 black-box victims span three architecture families. The CNN group comprises Inc-v3~\cite{szegedy2016inception}, DenseNet~\cite{huang2017densenet}, MobileNet~\cite{sandler2018mobilenetv2}, EffNet-b0~\cite{tan2019efficientnet}, ConvNeXt-t~\cite{liu2022convnext}, and RegNet-y~\cite{radosavovic2020regnet}. The CNN ensemble group contains three adversarially trained models: Inc-v3$_{\mathrm{ens3}}$, Inc-v3$_{\mathrm{ens4}}$, and IncRes-v2$_{\mathrm{ens}}$~\cite{tramer2018ensemble}. The Transformer group comprises ViT-b~\cite{dosovitskiy2021vit}, Swin-t~\cite{liu2021swin}, CaiT-s24~\cite{touvron2021cait}, and TNT-s~\cite{han2021tnt}. We use this partition consistently for table organization and family mean analysis. For defense evaluation, we additionally consider five representative mechanisms: HGD~\cite{liao2018defense}, JPEG~\cite{guo2017countering}, RS~\cite{cohen2019certified}, NRP~\cite{naseer2020self}, and NIPS-r3~\cite{kurakin2018adversarial}. To evaluate hyperparameter sensitivity on independent targets, we use six additional held-out models outside the main suite: AlexNet, SqueezeNet-1.1, and ShuffleNet-v2-1.0x (CNNs), and PVTv2-b2, XCiT-s12-p16, and Twins-SVT-s (Transformers).

\paragraph{Baselines and Implementation Details.}
We consider four base attack families: PGD~\cite{madry2018towards}, MI-FGSM~\cite{dong2018momentum}, TI-FGSM~\cite{dong2019translation}, and FoolMix~\cite{li2024foolmix}. Each base attacker is evaluated independently and in combination with SGM~\cite{wu2020sgm}, MBA~\cite{li2023mba}, or MFAA~\cite{10833658}, yielding 16 matched configurations in the main study. We use an $\ell_\infty$ budget of $\epsilon=16/255$, 10 iterations, and step size $1.6/255$. Unless otherwise specified, $K=3$ and the DCST look-ahead uses the same step size ($\rho=\alpha_s/\alpha=1$). The DINOv2 observer is frozen and shared across all configurations, while each baseline and enhanced pair retains identical projection, momentum, transformation, and companion strategy settings.

\subsection{Main Transferability and Defense Evaluation}

\begin{table*}[!t]
\centering

\small
\renewcommand{\arraystretch}{1.18}
\setlength{\aboverulesep}{0.6pt}
\setlength{\belowrulesep}{0.6pt}
\setlength{\tabcolsep}{0pt}

\newcolumntype{A}{>{\raggedright\arraybackslash}p{1.52cm}}
\newcolumntype{M}{>{\centering\arraybackslash}p{1.50cm}}
\newcolumntype{B}{>{\centering\arraybackslash}p{1.19cm}}
\newcolumntype{O}{>{\centering\bfseries\arraybackslash}p{1.00cm}}
\newcolumntype{D}{>{\columncolor{gray!8}\centering
    \bfseries\arraybackslash}p{0.87cm}}

\begin{tabular*}{\textwidth}{@{\extracolsep{\fill}}AMBODBODBODBOD@{}}
\toprule[0.8pt]

\multicolumn{14}{c}{
\textbf{Untargeted Attack, ResNet-50 Surrogate, ASR (\%) $\uparrow$}
}\\
\cmidrule(lr){1-14}

\multirow{2}{*}{\shortstack[l]{\textbf{Base}\\\textbf{Attack}}}
& \multirow{2}{*}{\shortstack{\textbf{Combined}\\\textbf{Method}}}
& \multicolumn{3}{c}{\textbf{CNN}}
& \multicolumn{3}{c}{\textbf{CNN Ensemble}}
& \multicolumn{3}{c}{\textbf{Transformer}}
& \multicolumn{3}{c}{\textbf{Avg. ASR}}\\

\cmidrule(lr){3-5}
\cmidrule(lr){6-8}
\cmidrule(lr){9-11}
\cmidrule(lr){12-14}

&
& \textbf{Baseline}
& \makebox[0pt][r]{$\rightarrow$\hspace{0.15em}}\textbf{Ours}
& \textbf{$\Delta$}
& \textbf{Baseline}
& \makebox[0pt][r]{$\rightarrow$\hspace{0.15em}}\textbf{Ours}
& \textbf{$\Delta$}
& \textbf{Baseline}
& \makebox[0pt][r]{$\rightarrow$\hspace{0.15em}}\textbf{Ours}
& \textbf{$\Delta$}
& \textbf{Baseline}
& \makebox[0pt][r]{$\rightarrow$\hspace{0.15em}}\textbf{Ours}
& \textbf{$\Delta$}\\

\midrule

\multirow{4}{*}{\textbf{PGD}}
& N/A
& 40.66 & 50.72 & +10.06
& 16.26 & 22.17 & +5.91
& 14.27 & 21.43 & +7.16
& 26.91 & 35.12 & +8.21\\

& SGM
& 59.68 & 69.23 & +9.55
& 22.75 & 30.97 & +8.22
& 27.90 & 37.34 & +9.44
& 41.38 & 50.59 & +9.21\\

& MBA
& 63.41 & 74.78 & +11.37
& 23.21 & 33.73 & +10.52
& 17.48 & 29.73 & +12.25
& 40.00 & 51.44 & +11.44\\

& MFAA
& 58.49 & 64.83 & +6.34
& 29.07 & 34.19 & +5.12
& 26.76 & 32.73 & +5.97
& 41.94 & 47.88 & +5.94\\

\midrule

\multirow{4}{*}{\textbf{MI-FGSM}}
& N/A
& 57.17 & 63.25 & +6.08
& 25.75 & 29.63 & +3.88
& 24.14 & 28.42 & +4.28
& 39.75 & 44.77 & +5.02\\

& SGM
& 71.40 & 77.53 & +6.13
& 32.17 & 37.63 & +5.46
& 36.97 & 42.45 & +5.48
& 51.75 & 57.53 & +5.78\\

& MBA
& 82.79 & 86.40 & +3.61
& 46.23 & 51.92 & +5.69
& 35.04 & 43.22 & +8.18
& 59.66 & 65.16 & +5.50\\

& MFAA
& 71.61 & 74.39 & +2.78
& 36.54 & 38.05 & +1.51
& 36.19 & 38.76 & +2.57
& 52.62 & 55.04 & +2.42\\

\midrule

\multirow{4}{*}{\textbf{TI-FGSM}}
& N/A
& 33.52 & 37.01 & +3.49
& 11.86 & 13.45 & +1.59
& 10.88 & 12.29 & +1.41
& 21.55 & 23.97 & +2.42\\

& SGM
& 52.94 & 57.43 & +4.49
& 17.55 & 20.07 & +2.52
& 23.13 & 24.95 & +1.82
& 35.60 & 38.81 & +3.21\\

& MBA
& 58.65 & 66.14 & +7.49
& 22.68 & 27.53 & +4.85
& 14.64 & 21.04 & +6.40
& 36.80 & 43.36 & +6.56\\

& MFAA
& 55.15 & 58.44 & +3.29
& 24.40 & 25.75 & +1.35
& 22.90 & 24.39 & +1.49
& 38.13 & 40.42 & +2.29\\

\midrule

\multirow{4}{*}{\textbf{FoolMix}}
& N/A
& 48.49 & 62.53 & +14.04
& 29.37 & 37.53 & +8.16
& 29.07 & 37.76 & +8.69
& 38.10 & 49.14 & +11.04\\

& SGM
& 50.21 & 53.37 & +3.16
& 19.79 & 20.75 & +0.96
& 25.85 & 26.99 & +1.14
& 35.69 & 37.72 & +2.03\\

& MBA
& 52.48 & 57.12 & +4.64
& 20.65 & 23.08 & +2.43
& 20.41 & 23.48 & +3.07
& 35.26 & 38.91 & +3.65\\

& MFAA
& 50.90 & 53.03 & +2.13
& 20.99 & 21.91 & +0.92
& 24.48 & 25.69 & +1.21
& 35.87 & 37.44 & +1.57\\

\bottomrule[0.8pt]
\end{tabular*}
\caption{Untargeted ASR (\%) across 16 attack configurations using ResNet-50 as the surrogate. Ours applies EAGC to each corresponding baseline, and $\Delta$ denotes the absolute gain over the baseline.}
\label{tab:main_full}
\end{table*}

\begin{figure*}[!t]
\centering
\includegraphics[width=1\textwidth]{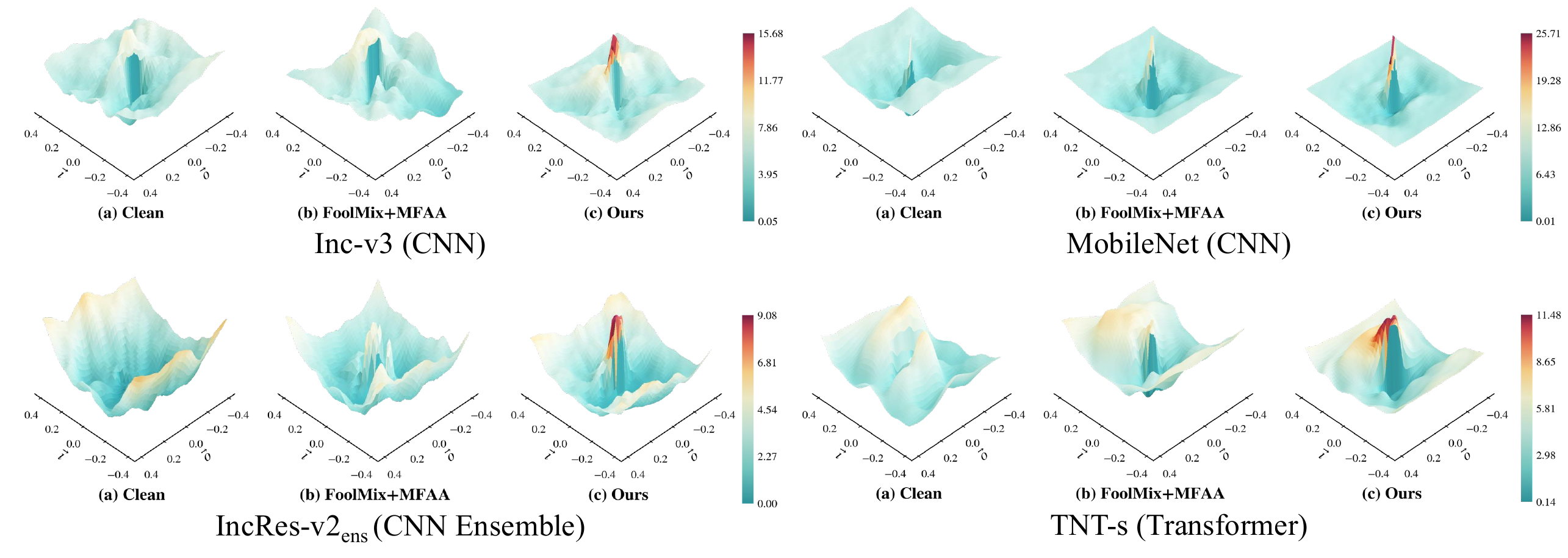}
\caption{Adversarial loss landscapes on four unseen victims. Surfaces are plotted along the gradient direction $\vec{i}$ and a random Rademacher direction $\vec{o}$ for the clean image, FoolMix+MFAA, and Ours (with EAGC).}
\label{fig:landscape}
\end{figure*}

\begin{table*}[!t]
\centering

\small
\renewcommand{\arraystretch}{1.20}
\setlength{\aboverulesep}{0.6pt}
\setlength{\belowrulesep}{0.6pt}
\setlength{\tabcolsep}{0pt}

\newcolumntype{K}{>{\raggedright\arraybackslash}p{1.52cm}}
\newcolumntype{L}{>{\centering\arraybackslash}p{1.40cm}}
\newcolumntype{N}{>{\centering\arraybackslash}p{1.10cm}}
\newcolumntype{P}{>{\centering\bfseries\arraybackslash}p{1.00cm}}

\begin{tabular*}{\textwidth}{@{\extracolsep{\fill}}KLNPNPNPNPNPNP@{}}
\toprule[0.8pt]

\multicolumn{14}{c}{
\textbf{Untargeted Attack under Defense Mechanisms, ResNet-50 Surrogate, ASR (\%) $\uparrow$}
}\\
\cmidrule(lr){1-14}

\multirow{2}{*}{\shortstack[l]{\textbf{Base}\\\textbf{Attack}}}
& \multirow{2}{*}{\shortstack{\textbf{Combined}\\\textbf{Method}}}
& \multicolumn{2}{c}{\textbf{HGD}}
& \multicolumn{2}{c}{\textbf{JPEG}}
& \multicolumn{2}{c}{\textbf{RS}}
& \multicolumn{2}{c}{\textbf{NRP}}
& \multicolumn{2}{c}{\textbf{NIPS-r3}}
& \multicolumn{2}{c}{\textbf{Avg. ASR}}\\

\cmidrule(lr){3-4}
\cmidrule(lr){5-6}
\cmidrule(lr){7-8}
\cmidrule(lr){9-10}
\cmidrule(lr){11-12}
\cmidrule(lr){13-14}

&
& \textbf{Baseline}
& \makebox[0pt][r]{$\rightarrow$\hspace{0.02em}}\textbf{Ours}
& \textbf{Baseline}
& \makebox[0pt][r]{$\rightarrow$\hspace{0.02em}}\textbf{Ours}
& \textbf{Baseline}
& \makebox[0pt][r]{$\rightarrow$\hspace{0.02em}}\textbf{Ours}
& \textbf{Baseline}
& \makebox[0pt][r]{$\rightarrow$\hspace{0.02em}}\textbf{Ours}
& \textbf{Baseline}
& \makebox[0pt][r]{$\rightarrow$\hspace{0.02em}}\textbf{Ours}
& \textbf{Baseline}
& \makebox[0pt][r]{$\rightarrow$\hspace{0.02em}}\textbf{Ours}\\

\midrule

\multirow{4}{*}{\textbf{PGD}}
& N/A
& 30.22 & 40.74
& 20.30 & 27.18
& 10.66 & 11.26
& 15.62 & 17.34
& 25.84 & 35.16
& 20.53 & 26.34\\

& SGM
& 45.70 & 57.02
& 27.92 & 36.36
& 12.52 & 13.58
& 18.98 & 20.64
& 40.24 & 50.46
& 29.07 & 35.61\\

& MBA
& 47.14 & 62.18
& 30.12 & 40.46
& 13.22 & 13.94
& 17.62 & 19.54
& 42.36 & 56.08
& 30.09 & 38.44\\

& MFAA
& 51.84 & 58.06
& 34.98 & 40.84
& 14.00 & 14.62
& 23.10 & 24.14
& 44.22 & 50.84
& 33.63 & 37.70\\

\midrule

\multirow{4}{*}{\textbf{MI-FGSM}}
& N/A
& 46.36 & 53.36
& 33.42 & 38.42
& 16.44 & 17.16
& 18.80 & 19.80
& 40.72 & 46.10
& 31.15 & 34.97\\

& SGM
& 58.34 & 66.36
& 39.80 & 46.96
& 19.16 & 20.26
& 21.12 & 21.64
& 53.08 & 60.76
& 38.30 & 43.20\\

& MBA
& 74.04 & 78.94
& 56.94 & 62.02
& 26.46 & 27.16
& 24.54 & 25.80
& 70.96 & 76.20
& 50.59 & 54.02\\

& MFAA
& 64.38 & 67.32
& 46.80 & 48.58
& 18.54 & 19.24
& 24.96 & 25.48
& 56.44 & 59.80
& 42.22 & 44.08\\

\bottomrule[0.8pt]
\end{tabular*}
\caption{Untargeted ASR (\%) against five defense mechanisms using ResNet-50 as the surrogate. Ours applies EAGC to each corresponding baseline under identical attack settings.}
\label{tab:defense_full}
\end{table*}

\paragraph{Overall Transferability.}
Table~\ref{tab:main_full} tests whether step-level gradient reconstruction complements standard optimizers, transforms, and surrogate perturbations. Across all 16 configurations on ResNet-50 and 13 unseen victims, EAGC raises mean ASR from 39.44\% to 44.83\%, improving every matched baseline. Margins are widest on weakly regularized baselines yet persist on diversified methods such as MI-FGSM+MBA and FoolMix, showing broad compatibility. Crucially, gains extend beyond standard CNNs to adversarially trained ensembles and Vision Transformers, demonstrating cross-family generalization rather than CNN similarity. Repeating 12 configurations on VGG-19~\cite{simonyan2015vgg} reproduces this trend without residual skip connections. Overall, reconstructing per-step gradient evidence delivers a consistent, orthogonal gain across diverse optimizers, companion strategies, and surrogate backbones.

\paragraph{Evaluation against Defense Mechanisms.}
Input defenses attenuate high-frequency perturbation artifacts through filtering, purification, or randomized smoothing. As shown in Table~\ref{tab:defense_full}, EAGC improves every matched PGD and MI-FGSM pair across all five defenses. The clearest gains appear under denoising (HGD), JPEG compression, and NIPS-r3, suggesting that multi-rival consensus and semantic patch motion yield changes less sensitive to local filtering. Under stronger purification (NRP) and randomized smoothing (RS), overall transfer rates and margins tighten across all methods, yet EAGC maintains a consistent positive margin even under aggressive input restoration.

\paragraph{Targeted Transfer.}
Targeted transfer probes a stricter capability than untargeted evasion, measuring targeted ASR as the percentage of adversarial examples classified into a prescribed target class rather than merely leaving the true label. Across PGD, TI-FGSM, and FoolMix configurations, EAGC raises mean targeted ASR from 0.50\% to 1.11\%, improving all configuration averages. Gains concentrate on standard CNNs, especially when paired with MBA, whereas adversarially trained ensembles and Transformers show smaller positive margins because target class semantics diverge more sharply across architectures and defenses. Although 10-step black-box targeted transfer remains challenging, these consistent gains show that EAGC also supplies effective gradient evidence for target-specific objectives.

\paragraph{Visualization of Adversarial Loss Landscapes.}
Transferable perturbations should sharply elevate unseen victim loss at $(a,b)=(0,0)$ and sustain that disruption across the surrounding neighborhood instead of remaining trapped in a low-loss basin or collapsing at a single point. Across four unseen architectures in Figure~\ref{fig:landscape} (Inc-v3, MobileNet, IncRes-v2$_{\mathrm{ens}}$, and TNT-s), clean images sit in deep low-loss valleys near the origin. On standard CNNs (Inc-v3 and MobileNet), FoolMix+MFAA already raises moderate central peaks, yet EAGC elevates peak loss substantially higher and forms a steeper central ridge. More revealingly, on the hardened ensemble (IncRes-v2$_{\mathrm{ens}}$) and Transformer (TNT-s), FoolMix+MFAA collapses into scattered low ridges near the origin, whereas EAGC sustains a prominent upper crest across the central region. Overall, these 2D slices $\mathcal{L}_{v}(\boldsymbol{u}+a\vec{i}+b\vec{o},y)$ show that EAGC induces higher and broader local loss elevation on unseen victims, aligning with the transfer gains in Table~\ref{tab:main_full}.

\subsection{Ablation and Further Analysis}
\begin{table}[t]
\centering
\begingroup
\small
\renewcommand{\arraystretch}{1.08}
\setlength{\tabcolsep}{1.2pt}
\begin{tabular*}{\linewidth}{@{\extracolsep{\fill}}llcccc@{}}
\toprule[0.8pt]
\multicolumn{6}{c}{\textbf{Untargeted Attack, ResNet-50 Surrogate, ASR (\%) $\uparrow$}}\\
\cmidrule(lr){1-6}
\multicolumn{2}{c}{\textbf{Method}} & \textbf{CNN} & \textbf{CNN Ens.} & \textbf{Trans.} & \textbf{Avg. ASR}\\
\midrule
\multirow{10}{*}{\textbf{PGD}}
& N/A & 40.66 & 16.26 & 14.27 & 26.91\\
& w/ fixed DINO & 40.19 & 16.25 & 14.63 & 26.80\\
& w/ RCGA, w/o DCST & 42.66 & 17.26 & 14.80 & 28.22\\
& w/o RCGA, w/ DCST & 48.25 & 20.88 & 19.00 & 32.93\\
& {w/ RCGA, w/ DCST} & \textbf{50.72} & \textbf{22.17} & \textbf{21.43} & \textbf{35.12}\\
\cmidrule(lr){2-6}
& SGM & 59.68 & 22.75 & 27.90 & 41.38\\
& w/ fixed DINO & 57.04 & 24.37 & 29.01 & 40.88\\
& w/ RCGA, w/o DCST & 61.65 & 24.19 & 28.27 & 42.74\\
& w/o RCGA, w/ DCST & 66.27 & 28.01 & 31.84 & 46.85\\
& {w/ RCGA, w/ DCST} & \textbf{69.23} & \textbf{30.97} & \textbf{37.34} & \textbf{50.59}\\
\bottomrule[0.8pt]
\end{tabular*}
\endgroup
\caption{Ablation of RCGA and DCST using ResNet-50 as the surrogate, with a fixed-reference DINO control.}
\label{tab:component_family}
\end{table}

\paragraph{Same Observer Control and Component Contributions.}
Table~\ref{tab:component_family} first tests whether merely adding the frozen DINOv2 observer accounts for the gains. Adding the fixed-reference MSE on normalized patch tokens against the clean image to CE with unit weight (\emph{w/ fixed DINO}) fails to improve mean ASR under either baseline and remains far below EAGC.

Disentangling the modules shows clear complementarity: DCST drives the larger share of average gain via local semantic displacement, while RCGA improves transfer without extra models and provides crucial added margin over DCST alone on robust ensembles and Vision Transformers, guiding the semantic probe away from surrogate-specific quirks. Meanwhile, CREC anchors both auxiliaries asymmetrically to the cross entropy gradient so conflicting cross-source components do not cancel out during fusion.

\begin{figure*}[!t]
	\centering
	\includegraphics[width=0.485\textwidth]{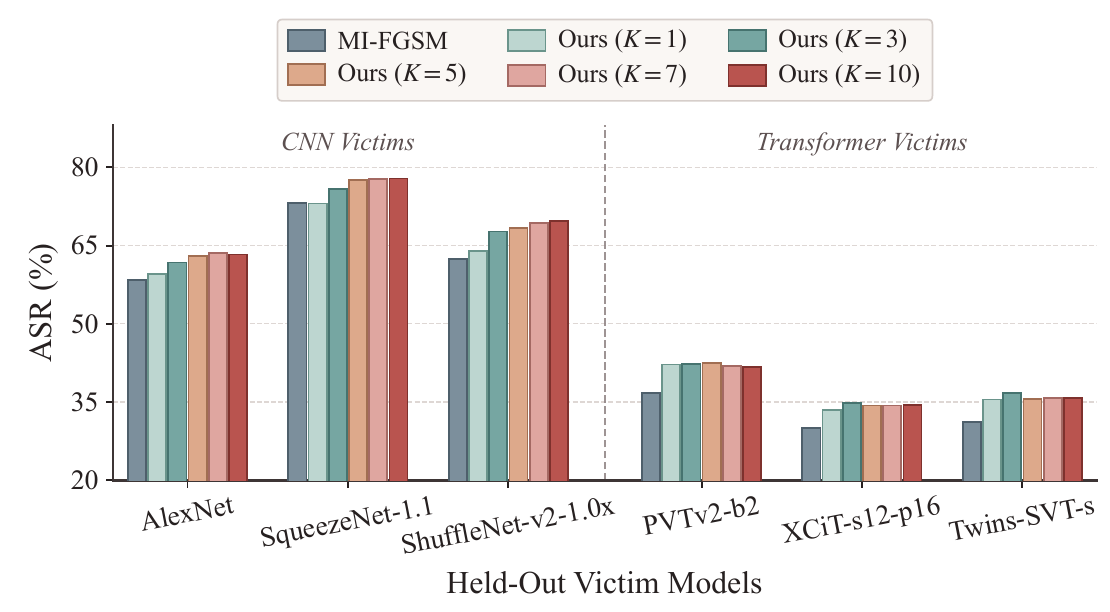}\hfill%
	\includegraphics[width=0.485\textwidth]{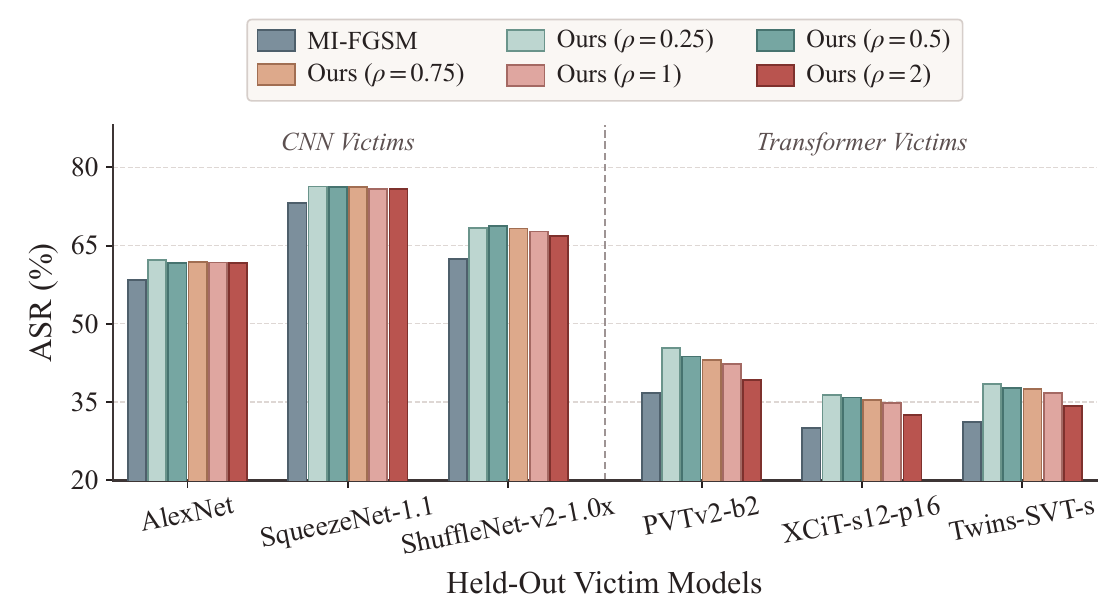}
	\caption{Hyperparameter sensitivity on six held-out victims. Per-model untargeted ASR (\%) is reported for MI-FGSM and Ours (with EAGC) across rival count $K$ (left) and semantic look-ahead ratio $\rho=\alpha_s/\alpha$ (right).}
	\label{fig:hyperparameter_pair}
\end{figure*}

\paragraph{Sensitivity to Key Hyperparameters.}
Figure~\ref{fig:hyperparameter_pair} evaluates hyperparameter sensitivity across the six held-out victim models. Increasing $K$ from $1$ to $3$ improves ASR on all six victims while larger rival sets add little further gain on the three Transformers, showing that useful boundary consensus concentrates in the top few competitors. A shorter look-ahead ($\rho=0.25$) achieves the highest ASR on five of the six victims, whereas overly large steps ($\rho=2$) degrade Transformer transfer. Fixing $K=3$ and $\rho=1$ ($\alpha_s=\alpha$) yields strong transferability without per-victim tuning.

\begin{figure}[!t]
\centering
\includegraphics[width=\linewidth]{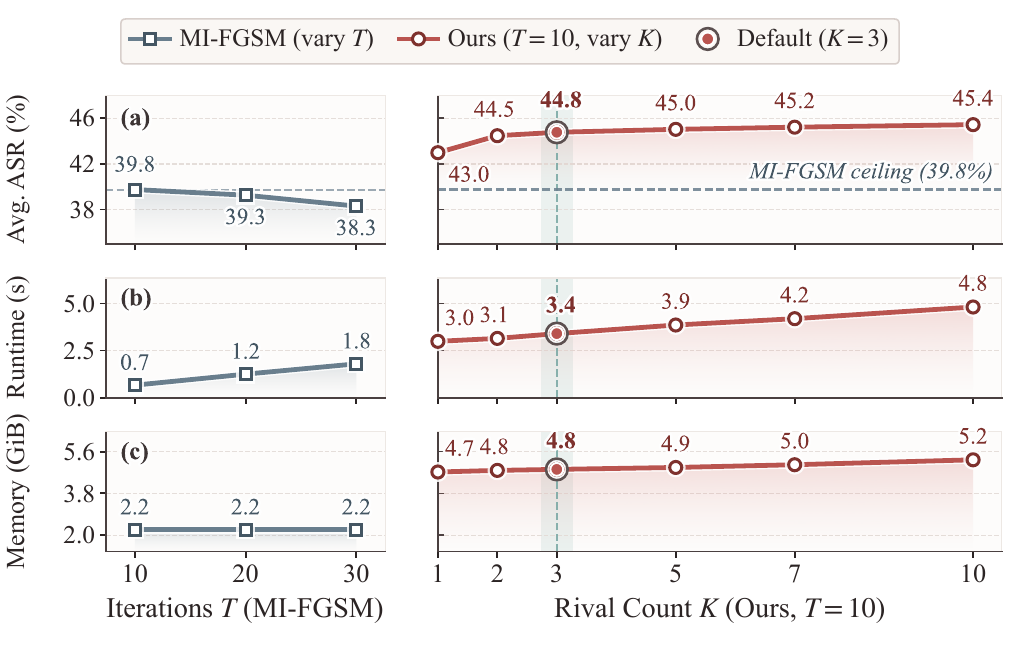}
\caption{Iteration saturation and computational tradeoff. Average ASR, batch runtime, and peak GPU memory are reported for MI-FGSM across iterations $T$ and Ours (with EAGC, $T=10$) across rival count $K$ ($K=3$ circled).}
\label{fig:mi_tradeoff}
\end{figure}

\paragraph{Iteration Saturation and Computational Tradeoff.}
Figure~\ref{fig:mi_tradeoff} separates single-step evidence quality from iteration count. Extending MI-FGSM from $T=10$ to $T=30$ lowers mean ASR, whereas 10-step EAGC surpasses all three MI-FGSM budgets at every tested $K$, showing that extra baseline iterations cannot substitute for richer per-step evidence. Gains taper past $K=3$ while runtime and memory scale steadily, making $K=3$ the efficiency knee.

\begin{table}[t]
	\centering
	\begingroup
	\small
	\renewcommand{\arraystretch}{1.12}
	\setlength{\tabcolsep}{1.0pt}
	\begin{tabular*}{\linewidth}{@{\extracolsep{\fill}}lcccc@{}}
		\toprule[0.8pt]
		\multicolumn{5}{c}{\textbf{Untargeted Attack, ASR (\%) $\uparrow$}} \\
		\cmidrule(lr){1-5}
		\textbf{Method} & \textbf{CNN} & \textbf{CNN Ens.} & \textbf{Trans.} & \textbf{Avg. ASR} \\
		\midrule
		\multicolumn{5}{c}{\textbf{Transformer Surrogate (ViT-B/16, 12 Victims)}} \\
		\cmidrule(lr){1-5}
		PGD, ${T\!=\!10}$& 39.11 & 24.93 & 50.11 & 38.32 \\
		{Ours, ${T\!=\!10}$} & \textbf{42.76} & \textbf{25.12} & \textbf{52.33} & \textbf{40.74} \\
		\midrule
		\multicolumn{5}{c}{\textbf{Matched Wall-Clock Time (ResNet-50, 13 Victims)}} \\
		\cmidrule(lr){1-5}
		PGD, ${T\!=\!300}$ & 58.09 & 18.25 & 22.20 & 37.85 \\
		{Ours, ${T\!=\!50}$} & \textbf{62.34} & \textbf{24.29} & \textbf{26.31} & \textbf{42.47} \\
		\bottomrule[0.8pt]
	\end{tabular*}
	\endgroup
	\caption{Surrogate generalization and matched-runtime evaluation. Ours applies EAGC to PGD. ViT-B/16 is excluded from its 12 victims, while ResNet-50 uses all 13.}
	\label{tab:generalization_budget}
\end{table}

\paragraph{Transformer Surrogate.}
As reported in Table~\ref{tab:generalization_budget}, we further test ViT-B/16 using the two architecture-agnostic logit probes ($M=2$) in RCGA to evaluate generalization beyond CNN surrogates. Together with rival boundary consensus, this lightweight configuration guides DINOv2 semantic transport effectively, consistently improving transfer across CNNs, adversarially trained ensembles, and distinct Transformer families.

\paragraph{Matched Runtime Comparison.}
To control for per-step compute, we compare PGD ($T=300$) and PGD+EAGC ($T=50$) on ResNet-50 at matched wall-clock time on an RTX 3090 (batch size 25, roughly 16.3--16.6s per batch). As shown in Table~\ref{tab:generalization_budget}, under identical budgets, EAGC raises mean ASR from 37.85\% to 42.47\%. Compared with 10-step PGD in Table~\ref{tab:main_full}, increasing PGD from 10 to 300 iterations mainly inflates within-family CNN transfer while leaving robust ensembles and Transformers behind 50-step EAGC, suggesting that extra iterations primarily reinforce surrogate-aligned patterns rather than cross-architecture evidence.

\section{Conclusion}
We introduced EAGC, a training-free and plug-compatible framework that improves adversarial transferability by reconstructing each update direction rather than altering optimizer rules. Combining RCGA and DCST via CREC mitigates classifier boundary conflict and surrogate bias without victim queries or generator training, consistently boosting transfer across 16 attack configurations, five defenses, CNN and Transformer surrogates, and matched runtime budgets. We expect this step-level evidence view to complement future optimization and model-level priors.

\noindent\textbf{Limitation.} Currently, our evaluation focuses on image classification and instantiates the semantic observer solely with a frozen DINOv2 backbone. Extending this step-level evidence construction to downstream tasks such as object detection and robust semantic segmentation~\cite{jiao2023pearl}, as well as exploring alternative self-supervised or vision-language observers, remains an important direction for future work.

\FloatBarrier
\setlength{\parfillskip}{0pt plus 1fil}
{\setlength{\bibsep}{0.9pt}
\bibliography{aaai2027}}

\clearpage
\appendix
\setlength{\parfillskip}{0pt plus .55\columnwidth}
\setcounter{table}{0}
\renewcommand{\thetable}{A\arabic{table}}

\twocolumn[
\begin{center}
    {\LARGE\bfseries Appendix\par}
    \vspace{1.2em}
\end{center}
]

\section{Additional Implementation Details}

\paragraph{Execution Environment and Pipeline Integration.}
Complementing Section~4.1 of the main paper, for ResNet-50 and VGG-19 we use the public 5,000-image surrogate-correct ImageNet validation subsets released by BPA~\cite{wang2023bpa}, whereas for ViT-B/16 we construct a 5,000-image class-balanced validation subset (five per class) correctly classified by ViT-B/16. All experiments run on a single NVIDIA GeForce RTX 3090 GPU with a mini-batch size of 25 and a non-shuffled data loader so that every matched baseline and EAGC pair processes identical batches in identical order. Surrogates, unseen victims, and the frozen DINOv2 ViT-S/14 observer run in evaluation mode (\texttt{eval()}) with autograd enabled solely on the input tensor. Validation images are resized to $256\times256$ and center-cropped to $224\times224$ in $[0,1]$ pixel space, where adversarial updates and $\ell_\infty$ projections onto $\mathcal{B}_\epsilon(\boldsymbol{x})$ are applied directly, while standard ImageNet channel normalization is performed inside each model forward pass. Because EAGC supplies a drop-in gradient $\boldsymbol{g}_t^{\mathrm{EAGC}}$ prior to $\mathcal{U}_{\mathcal A}$, the internal states $H_t^{\mathcal A}$ and companion hooks of each base attack remain unmodified.

\paragraph{Numerical Stabilizers.}
In Eqs.~(3), (4), (6), and (8) of the main paper, the numerical stabilizers are fixed across all experiments to $\xi_{\mathrm n}=10^{-12}$ for scale alignment $\mathcal{N}_t$, cosine similarity, and CREC conflict projection $\mathcal{P}$, $\xi_{\mathrm w}=10^{-6}$ for rival-consensus weight normalization, and $\xi_{\mathrm d}=10^{-6}$ for DINOv2 patch-token unit displacement normalization. All rescaling and conflict-projection operators are computed independently per image rather than pooled across the mini-batch.

\section{Extended Quantitative Results}

\subsection{Untargeted Transfer from VGG-19}

Table~\ref{tab:vgg_full} provides the full family-level breakdown underlying the VGG-19 cross-surrogate evaluation summarized in Section~4.2 of the main paper ($35.41\%\to39.70\%$ mean ASR). Unlike ResNet-50, VGG-19 uses a purely sequential convolutional stack without residual skip connections, testing whether EAGC depends on skip-path gradient propagation. Under the BPA surrogate-correct subset~\cite{wang2023bpa}, omitting SGM—which specifically attenuates residual skip gradients absent in VGG-19—yields 12 matched configurations across PGD, MI-FGSM, TI-FGSM, and FoolMix.

\begin{table*}[!t]
\centering
\small
\renewcommand{\arraystretch}{1.12}
\setlength{\aboverulesep}{0.55pt}
\setlength{\belowrulesep}{0.55pt}
\setlength{\tabcolsep}{0pt}

\newcolumntype{A}{>{\raggedright\arraybackslash}p{1.52cm}}
\newcolumntype{M}{>{\centering\arraybackslash}p{1.50cm}}
\newcolumntype{B}{>{\centering\arraybackslash}p{1.19cm}}
\newcolumntype{O}{>{\centering\bfseries\arraybackslash}p{1.00cm}}
\newcolumntype{D}{>{\columncolor{gray!8}\centering\bfseries\arraybackslash}p{0.87cm}}
\begin{tabular*}{\textwidth}{@{\extracolsep{\fill}}AMBODBODBODBOD@{}}
\toprule[0.8pt]

\multicolumn{14}{c}{
\textbf{Untargeted Attack, VGG-19 Surrogate, ASR (\%) $\uparrow$}
}\\
\cmidrule(lr){1-14}

\multirow{2}{*}{\shortstack[l]{\textbf{Base}\\\textbf{Attack}}}
& \multirow{2}{*}{\shortstack{\textbf{Combined}\\\textbf{Method}}}
& \multicolumn{3}{c}{\textbf{CNN}}
& \multicolumn{3}{c}{\textbf{CNN Ensemble}}
& \multicolumn{3}{c}{\textbf{Transformer}}
& \multicolumn{3}{c}{\textbf{Avg. ASR}}\\

\cmidrule(lr){3-5}
\cmidrule(lr){6-8}
\cmidrule(lr){9-11}
\cmidrule(lr){12-14}

&
& \textbf{Baseline}
& \makebox[0pt][r]{$\rightarrow$\hspace{0.15em}}\textbf{Ours}
& \textbf{$\Delta$}
& \textbf{Baseline}
& \makebox[0pt][r]{$\rightarrow$\hspace{0.15em}}\textbf{Ours}
& \textbf{$\Delta$}
& \textbf{Baseline}
& \makebox[0pt][r]{$\rightarrow$\hspace{0.15em}}\textbf{Ours}
& \textbf{$\Delta$}
& \textbf{Baseline}
& \makebox[0pt][r]{$\rightarrow$\hspace{0.15em}}\textbf{Ours}
& \textbf{$\Delta$}\\

\midrule

\multirow{3}{*}{\textbf{PGD}}
& N/A
& 33.50 & 44.38 & +10.88
& 11.26 & 16.66 & +5.40
& 10.55 & 17.97 & +7.42
& 21.30 & 29.86 & +8.56\\

& MBA
& 59.26 & 69.56 & +10.30
& 21.10 & 29.40 & +8.30
& 21.29 & 32.55 & +11.26
& 38.77 & 48.90 & +10.13\\

& MFAA
& 44.18 & 51.49 & +7.31
& 15.88 & 20.00 & +4.12
& 13.71 & 18.69 & +4.98
& 28.27 & 34.13 & +5.86\\

\midrule

\multirow{3}{*}{\textbf{MI-FGSM}}
& N/A
& 49.12 & 55.37 & +6.25
& 17.07 & 20.63 & +3.56
& 17.71 & 22.00 & +4.29
& 32.06 & 37.09 & +5.03\\

& MBA
& 75.40 & 79.41 & +4.01
& 32.39 & 37.31 & +4.92
& 33.07 & 39.54 & +6.47
& 52.45 & 57.42 & +4.97\\

& MFAA
& 67.61 & 70.36 & +2.75
& 27.45 & 28.69 & +1.24
& 24.27 & 26.01 & +1.74
& 45.00 & 47.10 & +2.10\\

\midrule

\multirow{3}{*}{\textbf{TI-FGSM}}
& N/A
& 28.46 & 31.73 & +3.27
& 8.78 & 9.81 & +1.03
& 8.94 & 10.23 & +1.29
& 17.91 & 20.06 & +2.15\\

& MBA
& 54.45 & 58.63 & +4.18
& 16.65 & 19.35 & +2.70
& 18.60 & 22.61 & +4.01
& 34.70 & 38.48 & +3.78\\

& MFAA
& 53.71 & 55.34 & +1.63
& \textbf{20.93} & \textnormal{20.73} & -0.20
& 17.22 & 17.57 & +0.35
& 34.92 & 35.73 & +0.81\\

\midrule

\multirow{3}{*}{\textbf{FoolMix}}
& N/A
& 69.77 & 74.59 & +4.82
& 39.35 & 41.04 & +1.69
& 26.25 & 32.43 & +6.18
& 49.36 & 53.88 & +4.52\\

& MBA
& 53.87 & 57.49 & +3.62
& 19.45 & 21.45 & +2.00
& 18.03 & 20.99 & +2.96
& 34.90 & 37.94 & +3.04\\

& MFAA
& 54.71 & 55.42 & +0.71
& 20.64 & 20.84 & +0.20
& 17.31 & 17.71 & +0.40
& 35.34 & 35.84 & +0.50\\

\bottomrule[0.8pt]
\end{tabular*}
\caption{Untargeted ASR (\%) across 12 attack configurations using VGG-19 as the surrogate. Ours applies EAGC to each corresponding baseline, $\Delta$ denotes the absolute gain over the baseline, and higher values in each matched pair are shown in bold.}
\label{tab:vgg_full}
\end{table*}

\begin{table*}[!t]
\centering
\resizebox{\textwidth}{!}{%
\begin{threeparttable}
\small
\renewcommand{\arraystretch}{1.08}
\setlength{\aboverulesep}{0.45pt}
\setlength{\belowrulesep}{0.45pt}
\setlength{\tabcolsep}{2.8pt}
\begin{tabular}{lc cccccc ccc cccc c}
\toprule[0.8pt]
\multicolumn{16}{c}{\textbf{Targeted Attack, ResNet-50 Surrogate, ASR (\%) $\uparrow$}}\\
\cmidrule(lr){1-16}
\multirow{2}{*}{\shortstack[l]{\textbf{Base}\\\textbf{Attack}}} & \multirow{2}{*}{\shortstack{\textbf{Combined}\\\textbf{Method}}} & \multicolumn{6}{c}{\textbf{CNN}} & \multicolumn{3}{c}{\textbf{CNN Ensemble}} & \multicolumn{4}{c}{\textbf{Transformer}} & \multirow{2}{*}{\textbf{Avg. ASR}}\\
\cmidrule(lr){3-8}\cmidrule(lr){9-11}\cmidrule(lr){12-15}
 & & Inc-v3 & DenseNet & MobileNet & EffNet-b0 & ConvNeXt-t & RegNet-y & Inc-v3$_{\mathrm{ens3}}$ & Inc-v3$_{\mathrm{ens4}}$ & IncRes-v2$_{\mathrm{ens}}$ & ViT-b & Swin-t & CaiT-s24 & TNT-s & \\
\midrule
\multirow{8}{*}{\textbf{PGD}} & N/A & 0.04 & 0.16 & 0.18 & 0.10 & 0.02 & 0.08 & 0.02 & 0.00 & 0.00 & 0.00 & 0.06 & 0.00 & 0.00 & 0.05\\
 & \cellcolor{gray!10}\textbf{Ours} & \cellcolor{gray!10}\textbf{0.22} & \cellcolor{gray!10}\textbf{0.90} & \cellcolor{gray!10}\textbf{0.56} & \cellcolor{gray!10}\textbf{0.40} & \cellcolor{gray!10}\textbf{0.32} & \cellcolor{gray!10}\textbf{0.44} & \cellcolor{gray!10}\textbf{0.06} & \cellcolor{gray!10}\textbf{0.04} & \cellcolor{gray!10}\textbf{0.02} & \cellcolor{gray!10}0.00 & \cellcolor{gray!10}\textbf{0.36} & \cellcolor{gray!10}\textbf{0.14} & \cellcolor{gray!10}\textbf{0.20} & \cellcolor{gray!10}\textbf{0.28}\\
 & SGM & 0.10 & 0.94 & 0.82 & 0.36 & 0.30 & 0.42 & 0.02 & 0.04 & 0.04 & 0.00 & 0.20 & 0.04 & 0.08 & 0.26\\
 & \cellcolor{gray!10}\textbf{Ours} & \cellcolor{gray!10}\textbf{0.84} & \cellcolor{gray!10}\textbf{2.74} & \cellcolor{gray!10}\textbf{2.20} & \cellcolor{gray!10}\textbf{2.00} & \cellcolor{gray!10}\textbf{1.64} & \cellcolor{gray!10}\textbf{1.88} & \cellcolor{gray!10}\textbf{0.12} & \cellcolor{gray!10}\textbf{0.16} & \cellcolor{gray!10}0.04 & \cellcolor{gray!10}\textbf{0.18} & \cellcolor{gray!10}\textbf{1.10} & \cellcolor{gray!10}\textbf{0.46} & \cellcolor{gray!10}\textbf{0.56} & \cellcolor{gray!10}\textbf{1.07}\\
 & MBA & 0.64 & 5.42 & 5.14 & 2.32 & 0.70 & 1.70 & 0.16 & 0.14 & 0.06 & 0.00 & 0.34 & 0.12 & 0.12 & 1.30\\
 & \cellcolor{gray!10}\textbf{Ours} & \cellcolor{gray!10}\textbf{1.70} & \cellcolor{gray!10}\textbf{9.58} & \cellcolor{gray!10}\textbf{8.86} & \cellcolor{gray!10}\textbf{5.10} & \cellcolor{gray!10}\textbf{2.86} & \cellcolor{gray!10}\textbf{4.40} & \cellcolor{gray!10}\textbf{0.60} & \cellcolor{gray!10}\textbf{0.44} & \cellcolor{gray!10}\textbf{0.28} & \cellcolor{gray!10}\textbf{0.18} & \cellcolor{gray!10}\textbf{1.96} & \cellcolor{gray!10}\textbf{0.92} & \cellcolor{gray!10}\textbf{0.88} & \cellcolor{gray!10}\textbf{2.90}\\
 & MFAA & 0.28 & 1.30 & 0.68 & 0.48 & 0.34 & 0.36 & 0.12 & 0.06 & 0.00 & 0.00 & 0.20 & 0.04 & 0.06 & 0.30\\
 & \cellcolor{gray!10}\textbf{Ours} & \cellcolor{gray!10}\textbf{0.46} & \cellcolor{gray!10}\textbf{1.96} & \cellcolor{gray!10}\textbf{1.16} & \cellcolor{gray!10}\textbf{0.86} & \cellcolor{gray!10}\textbf{0.70} & \cellcolor{gray!10}\textbf{0.90} & \cellcolor{gray!10}\textbf{0.22} & \cellcolor{gray!10}\textbf{0.16} & \cellcolor{gray!10}\textbf{0.10} & \cellcolor{gray!10}\textbf{0.02} & \cellcolor{gray!10}\textbf{0.56} & \cellcolor{gray!10}\textbf{0.16} & \cellcolor{gray!10}\textbf{0.20} & \cellcolor{gray!10}\textbf{0.57}\\
\midrule
\multirow{8}{*}{\textbf{TI-FGSM}} & N/A & 0.02 & 0.10 & 0.06 & 0.04 & 0.04 & 0.04 & 0.02 & 0.00 & 0.00 & 0.00 & 0.04 & 0.00 & 0.00 & 0.03\\
 & \cellcolor{gray!10}\textbf{Ours} & \cellcolor{gray!10}\textbf{0.04} & \cellcolor{gray!10}\textbf{0.40} & \cellcolor{gray!10}\textbf{0.32} & \cellcolor{gray!10}\textbf{0.22} & \cellcolor{gray!10}\textbf{0.24} & \cellcolor{gray!10}\textbf{0.18} & \cellcolor{gray!10}\textbf{0.04} & \cellcolor{gray!10}\textbf{0.02} & \cellcolor{gray!10}\textbf{0.04} & \cellcolor{gray!10}0.00 & \cellcolor{gray!10}\textbf{0.18} & \cellcolor{gray!10}\textbf{0.06} & \cellcolor{gray!10}\textbf{0.10} & \cellcolor{gray!10}\textbf{0.14}\\
 & SGM & 0.02 & 0.30 & 0.36 & 0.16 & 0.14 & 0.16 & 0.04 & 0.02 & 0.00 & 0.00 & 0.04 & 0.00 & 0.04 & 0.10\\
 & \cellcolor{gray!10}\textbf{Ours} & \cellcolor{gray!10}\textbf{0.26} & \cellcolor{gray!10}\textbf{1.90} & \cellcolor{gray!10}\textbf{1.42} & \cellcolor{gray!10}\textbf{0.82} & \cellcolor{gray!10}\textbf{1.30} & \cellcolor{gray!10}\textbf{0.84} & \cellcolor{gray!10}\textbf{0.12} & \cellcolor{gray!10}\textbf{0.06} & \cellcolor{gray!10}\textbf{0.06} & \cellcolor{gray!10}\textbf{0.08} & \cellcolor{gray!10}\textbf{0.72} & \cellcolor{gray!10}\textbf{0.24} & \cellcolor{gray!10}\textbf{0.30} & \cellcolor{gray!10}\textbf{0.62}\\
 & MBA & 0.52 & 6.60 & 5.18 & 2.18 & 0.96 & 1.92 & 0.18 & 0.18 & 0.08 & 0.02 & 0.34 & 0.20 & 0.16 & 1.42\\
 & \cellcolor{gray!10}\textbf{Ours} & \cellcolor{gray!10}\textbf{1.20} & \cellcolor{gray!10}\textbf{10.80} & \cellcolor{gray!10}\textbf{8.76} & \cellcolor{gray!10}\textbf{4.50} & \cellcolor{gray!10}\textbf{2.60} & \cellcolor{gray!10}\textbf{3.82} & \cellcolor{gray!10}\textbf{0.34} & \cellcolor{gray!10}\textbf{0.26} & \cellcolor{gray!10}\textbf{0.12} & \cellcolor{gray!10}\textbf{0.10} & \cellcolor{gray!10}\textbf{0.98} & \cellcolor{gray!10}\textbf{0.52} & \cellcolor{gray!10}\textbf{0.38} & \cellcolor{gray!10}\textbf{2.64}\\
 & MFAA & 0.26 & 1.32 & 0.36 & 0.46 & 0.46 & 0.32 & 0.04 & 0.02 & 0.00 & 0.00 & 0.12 & 0.06 & 0.08 & 0.27\\
 & \cellcolor{gray!10}\textbf{Ours} & \cellcolor{gray!10}\textbf{0.36} & \cellcolor{gray!10}\textbf{1.82} & \cellcolor{gray!10}\textbf{0.80} & \cellcolor{gray!10}\textbf{0.70} & \cellcolor{gray!10}\textbf{0.84} & \cellcolor{gray!10}\textbf{0.74} & \cellcolor{gray!10}\textbf{0.06} & \cellcolor{gray!10}\textbf{0.04} & \cellcolor{gray!10}\textbf{0.02} & \cellcolor{gray!10}0.00 & \cellcolor{gray!10}\textbf{0.52} & \cellcolor{gray!10}\textbf{0.12} & \cellcolor{gray!10}\textbf{0.16} & \cellcolor{gray!10}\textbf{0.48}\\
\midrule
\multirow{8}{*}{\textbf{FoolMix}} & N/A & 0.30 & 0.82 & 0.26 & 0.44 & 0.64 & 0.40 & 0.12 & 0.08 & 0.06 & 0.02 & 0.22 & 0.10 & 0.04 & 0.27\\
 & \cellcolor{gray!10}\textbf{Ours} & \cellcolor{gray!10}\textbf{1.30} & \cellcolor{gray!10}\textbf{4.08} & \cellcolor{gray!10}\textbf{1.40} & \cellcolor{gray!10}\textbf{1.72} & \cellcolor{gray!10}\textbf{2.18} & \cellcolor{gray!10}\textbf{1.04} & \cellcolor{gray!10}\textbf{0.32} & \cellcolor{gray!10}\textbf{0.14} & \cellcolor{gray!10}\textbf{0.08} & \cellcolor{gray!10}\textbf{0.20} & \cellcolor{gray!10}\textbf{1.08} & \cellcolor{gray!10}\textbf{0.62} & \cellcolor{gray!10}\textbf{0.50} & \cellcolor{gray!10}\textbf{1.13}\\
 & SGM & 0.12 & 1.38 & 0.56 & 0.36 & 0.92 & 0.48 & 0.06 & 0.04 & 0.00 & 0.02 & 0.30 & 0.08 & 0.20 & 0.35\\
 & \cellcolor{gray!10}\textbf{Ours} & \cellcolor{gray!10}\textbf{0.42} & \cellcolor{gray!10}\textbf{2.76} & \cellcolor{gray!10}\textbf{1.68} & \cellcolor{gray!10}\textbf{1.14} & \cellcolor{gray!10}\textbf{2.00} & \cellcolor{gray!10}\textbf{1.36} & \cellcolor{gray!10}\textbf{0.10} & \cellcolor{gray!10}\textbf{0.06} & \cellcolor{gray!10}\textbf{0.06} & \cellcolor{gray!10}\textbf{0.08} & \cellcolor{gray!10}\textbf{0.90} & \cellcolor{gray!10}\textbf{0.20} & \cellcolor{gray!10}\textbf{0.26} & \cellcolor{gray!10}\textbf{0.85}\\
 & MBA & 0.54 & 7.42 & 3.80 & 1.92 & 1.94 & 1.56 & 0.08 & 0.06 & 0.04 & 0.04 & 0.66 & 0.08 & 0.24 & 1.41\\
 & \cellcolor{gray!10}\textbf{Ours} & \cellcolor{gray!10}\textbf{1.12} & \cellcolor{gray!10}\textbf{8.96} & \cellcolor{gray!10}\textbf{5.92} & \cellcolor{gray!10}\textbf{3.40} & \cellcolor{gray!10}\textbf{3.74} & \cellcolor{gray!10}\textbf{3.12} & \cellcolor{gray!10}\textbf{0.14} & \cellcolor{gray!10}\textbf{0.10} & \cellcolor{gray!10}0.04 & \cellcolor{gray!10}0.04 & \cellcolor{gray!10}\textbf{1.64} & \cellcolor{gray!10}\textbf{0.30} & \cellcolor{gray!10}\textbf{0.40} & \cellcolor{gray!10}\textbf{2.22}\\
 & MFAA & 0.18 & 1.42 & 0.38 & 0.30 & 0.78 & 0.32 & \textbf{0.06} & 0.02 & 0.00 & \textbf{0.02} & 0.26 & 0.00 & 0.12 & 0.30\\
 & \cellcolor{gray!10}\textbf{Ours} & \cellcolor{gray!10}\textbf{0.24} & \cellcolor{gray!10}\textbf{1.98} & \cellcolor{gray!10}\textbf{0.52} & \cellcolor{gray!10}\textbf{0.50} & \cellcolor{gray!10}\textbf{1.08} & \cellcolor{gray!10}\textbf{0.60} & \cellcolor{gray!10}0.02 & \cellcolor{gray!10}0.02 & \cellcolor{gray!10}0.00 & \cellcolor{gray!10}0.00 & \cellcolor{gray!10}\textbf{0.48} & \cellcolor{gray!10}\textbf{0.08} & \cellcolor{gray!10}\textbf{0.18} & \cellcolor{gray!10}\textbf{0.44}\\
\bottomrule[0.8pt]
\end{tabular}
\end{threeparttable}}
\caption{Targeted ASR (\%) across 12 attack configurations against 13 unseen victims using ResNet-50 as the surrogate. Ours applies EAGC to each corresponding baseline, and strictly higher values in each matched pair are shown in bold.}
\label{tab:target_full}
\end{table*}

EAGC improves overall Avg.\ ASR across all 12 configurations. Margins are widest on PGD-based settings, where unregularized single-step updates otherwise adhere closely to the local boundary geometry of VGG-19, while remaining consistently positive when combined with momentum, input transformations, Bayesian surrogates, or intermediate-feature aggregation. Across victim families, 23 of the 24 non-CNN comparisons improve, and Vision Transformer gains match or exceed within-family CNN gains under strong combinations such as MBA and FoolMix, indicating that EAGC reduces source-specific overfitting rather than relying on residual pathways or convolutional similarity.

\subsection{Per-Victim Targeted Transfer on ResNet-50}

Table~\ref{tab:target_full} presents the complete $12\times13$ per-victim targeted transfer matrix underlying the summary in Section~4.2 of the main paper ($0.50\%\to1.11\%$ overall). Across all 156 matched attack-victim pairs, EAGC strictly improves 146 cells, ties on 8, and decreases slightly on only 2 cells, while improving every configuration average and lifting 18 of the 22 zero-ASR baseline cells to non-zero transfer rates.

Pairing EAGC with Bayesian surrogate diversity (MBA) yields the strongest targeted synergy across base optimizers, as multi-hypothesis weight perturbation and conflict-filtered semantic transport jointly stabilize target-class alignment. Across individual architectures, standard and modern CNNs exhibit the clearest response, hierarchical Transformers such as Swin-t show consistent moderate gains, and adversarially trained ensembles together with plain ViT-b remain the hardest targets due to sharper cross-architecture divergence in target-class decision regions.

\FloatBarrier
\end{document}